\pdfoutput=1
\documentclass[3p,times,authoryear,nopreprintline]{elsarticle}

\usepackage[T1]{fontenc}
\usepackage{graphicx}
\usepackage{booktabs}
\usepackage{multirow}
\usepackage{array}
\usepackage{tabularx}
\usepackage{amsmath}

\usepackage{amssymb}
\usepackage{xcolor}
\usepackage{microtype}
\usepackage{float}
\usepackage[section]{placeins}
\usepackage{xurl}
\usepackage[colorlinks=true,linkcolor=blue!45!black,citecolor=blue!45!black,urlcolor=blue!45!black]{hyperref}

\definecolor{valueblue}{HTML}{0072B2}
\definecolor{signalteal}{HTML}{009E73}
\definecolor{accentorange}{HTML}{D55E00}

\newcommand{\maskap}{\mathrm{AP}}
\newcommand{\verdict}[1]{\textsc{#1}}
\newcommand{\method}[1]{#1}
\journal{Medical Image Analysis}

\begin{document}
\begin{frontmatter}

\title{PhantomGate: A compute-matched test of when unlabeled video pays off in surgical instrument segmentation}

\author[ut]{Niran Nataraj\corref{cor1}}
\ead{niran@g.ecc.u-tokyo.ac.jp}
\author[ut]{Kenji Kawashima}
\ead{kkawa729@g.ecc.u-tokyo.ac.jp}
\cortext[cor1]{Corresponding author.}
\affiliation[ut]{organization={Department of Information Physics and Computing, Graduate School of Information Science and Technology, The University of Tokyo},
  addressline={7-3-1 Hongo, Bunkyo-ku},
  city={Tokyo},
  postcode={113-8656},
  country={Japan}}

\begin{abstract}
Instrument segmentation models, central to computer-assisted surgery, are trained on pixel-level masks drawn by experts. Self-training alleviates this burden by pseudo-labeling video with a teacher trained on these masks and training a student on the enlarged dataset. Such pipelines are typically judged against the teacher, a comparison that grants the student far more training. On the EndoVis-2018 clasper, longer training alone accounts for 71\% of one student's advantage, which we call a phantom gain. We introduce the compute-matched control, a supervised model trained on the same masks for as long as teacher and student combined, and pair it with each student over ten seeds with a $\pm0.02$ tie margin in mask average precision (AP). With 150 expert masks, supervised training saturates, as doubling it changes AP by less than 0.01 on Robust-MIS and the clasper. A student given equal compute and 1,200 teacher-labeled frames gains 0.0444 AP on Robust-MIS and 0.0259 on the clasper over its control, and at least 0.0226 and 0.0235 over four stronger controls. A two-by-two design shows that longer training improves a student equivalent to its control more efficiently than new video. The Robust-MIS gains persist on new patients and an unseen surgery type in the official test release. Building on these findings, we introduce \method{PhantomGate}, a decision rule that tells a team whether to deploy, retry, keep the teacher or add seeds. With 50 expert masks, PhantomGate holds back a student that underperforms its control in every seed, which the teacher comparison misses.
\end{abstract}


\end{frontmatter}

\section{Introduction}
\label{sec:intro}

Surgical instrument segmentation relies on expert masks that delineate each instrument at the pixel level, and annotating a single laparoscopic frame in this way takes several minutes \citep{debacker2022annotation}. These masks must be drawn by surgeons, whose time is scarce \citep{ward2021annotation}, and annotated frames for a new hospital or procedure are therefore rarely available in sufficient number. Unlabeled video and computing time, by contrast, are abundant and readily available. Surgery generates far more video than experts can annotate \citep{sages2023video}, and the graphics processing units (GPUs) used for training remain idle between experiments. Self-training exploits both resources \citep{lee2013pseudolabel,xie2020noisystudent}. A teacher model trained on the few available expert masks predicts masks for the unlabeled video, termed pseudo-masks, and the frames on which it is most confident form a pool of \emph{retained frames}. A student model is then trained on the expert masks and the pseudo-masks jointly. When the student outperforms its teacher, the gain is attributed to the video.

\begin{figure*}[t]
\centering
\includegraphics[width=\textwidth]{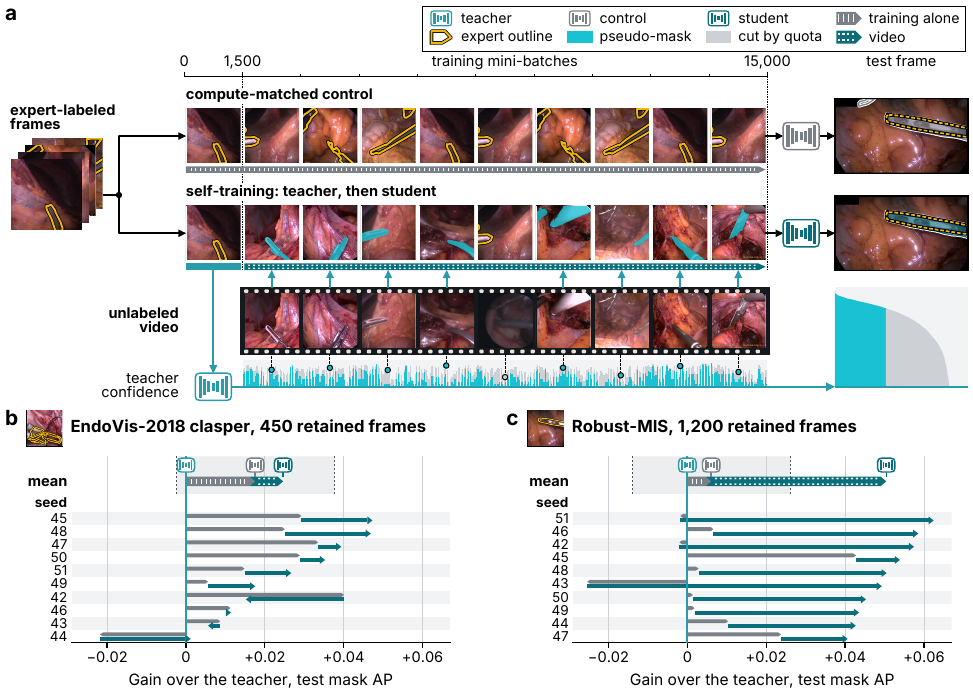}
\caption{Self-training against its compute-matched control. (a)~On
Robust-MIS both arms spend 15,000 mini-batches. The control trains on the expert-labeled frames. In the other arm, the teacher trains on them and scores every video frame (strip below the film, ranked and cut by the quota at bottom right), and the student trains on the expert-labeled frames plus those the teacher ranks highest. The top right shows one seed's predictions on a test frame.
(b,~c)~The student's gain over its teacher, split into the contribution of training alone (control minus teacher) and that of the video (student minus control),
for the mean and each seed. The gray band spans $\pm0.02$ AP around the
control's mean.}
\label{fig:teaser}
\end{figure*}

That comparison favors the student, which trains for many more mini-batches
than its teacher did, and part of its advantage could have come from training the
supervised model for longer, with no video at all. A student with 450 retained frames outperforms its teacher by $+0.0246$ mask average precision (AP) on
the clasper, the jaws that grasp tissue, in EndoVis-2018
\citep{allan2020endovis2018}, a benchmark of porcine procedures recorded on a
da Vinci system. Against a supervised model trained for as many mini-batches
as teacher and student together, that advantage shrinks to $+0.0071$, inside
the equivalence margin we use below. Training alone would thus have produced 71\% of the apparent gain, the part we call a \emph{phantom gain}
(Fig.~\ref{fig:teaser}b). On Robust-MIS
\citep{ross2021robustmis,maierhein2021heico}, recorded in laparoscopic
colorectal surgery, a student with 1,200 retained frames retains almost all of its advantage over the teacher under this comparison (Fig.~\ref{fig:teaser}c).

Evaluations of semi-supervised learning have long warned that weak reference
models flatter new methods \citep{oliver2018realistic,su2021realistic}.
Surgical teams still lack a measurement that separates what the video
contributes from what the additional training contributes, and a rule that tells them when the video justifies its training. To provide both, we introduce the \emph{compute-matched control}, a supervised model trained on the same expert masks with the same training settings for as many mini-batches as teacher and student consume together, and pair it with every self-training pipeline (Fig.~\ref{fig:teaser}). We call the student's AP minus that
of its control the \emph{value} of self-training. Each of ten seeds gives student and control the same labeled sample, and their differences are therefore paired.
A difference counts as a tie when it is shown to lie inside an equivalence margin of $\pm0.02$ AP, corresponding to about 75 correctly detected instruments on the Robust-MIS test split. Each comparison then ends in one of four decisions, to promote the student to deployment, retry with longer student training or more unlabeled frames, keep the teacher, or add seeds. We also measure the gain in AP from each of a team's three
resources (expert masks, unlabeled video and training time).

With 150 expert masks, training the supervised model twice as long leaves its AP within the margin on Robust-MIS and the EndoVis-2018 clasper, as does training it four times as long on Robust-MIS. At equal compute, a student trained with 1,200 retained frames surpasses the twice-as-long supervised model by $+0.0444$ AP on Robust-MIS and by $+0.0259$ on the clasper. Against every stronger control
we built on the internal test splits (four supervised controls,
Section~\ref{sec:stronger}), the student's advantage remains at least $+0.0226$ AP on Robust-MIS and $+0.0235$ on the clasper. A two-by-two design attributes the rise in value from 450 to 1,200 retained frames to the additional frames and to the student's longer training. On the primary endpoints the two effects add without detectable interaction, and on Robust-MIS the student's training carries most of the rise. The most efficient way to retry a pipeline that is equivalent to its control is therefore to train its student
longer on the frames it already has. The gains persist at all three pool sizes we tested on the official Robust-MIS test release, recorded at the same hospital but with new patients and a surgery type absent from training.

Unlabeled video does not help in every setting, and on EndoVis-2018 the student trained with 50 expert masks underperforms its control on the clasper in all ten seeds. The comparison with the teacher does not reveal this shortfall,
and the student would pass both content controls, which train students on
permuted or empty targets. Building on these findings, we introduce \method{PhantomGate}, a decision rule named for the phantom gains it screens out, which a team applies to its own frames and whose error rates we characterize by simulation.

We make four contributions. \begin{enumerate} \item We introduce the compute-matched control as a fair measure of what unlabeled video adds to surgical instrument segmentation, and we test it on two public benchmarks against four stronger supervised controls. \item We separate the effect of additional retained frames from that of longer student training with a two-by-two design. \item We measure what expert masks, retained frames and training time each contribute, including the gain that expert masks on the retained frames would add, and we replicate these findings on the official Robust-MIS test release. \item We propose \method{PhantomGate}, a decision rule with simulated error rates that turns the comparison into one of the four decisions on a team's own data, and we release it with the code and the per-seed results of every comparison.
\end{enumerate}
A supplementary video presents the study design, the compute-matched
comparison and the decision rule.

\section{Related work}
\label{sec:related}

\subsection{Self-training and semi-supervised instrument segmentation}

Instrument segmenters, from U-Net variants to promptable models built on
the Segment Anything Model (SAM), are still trained on expert masks
\citep{shvets2018instrument,gonzalez2020isinet,kirillov2023sam,yue2024surgicalsam},
and learning from few labels is a long-standing theme of medical image
analysis \citep{cheplygina2019notsosupervised}. In self-training, a model
labels unlabeled frames with its own predictions and then trains on these
pseudo-labels \citep{lee2013pseudolabel,vanengelen2020ssl}, at the risk of
reinforcing its own errors \citep{arazo2020pseudolabeling}. Mean Teacher
averages a student's weights into its teacher \citep{tarvainen2017meanteacher},
and FixMatch keeps only confident pseudo-labels \citep{sohn2020fixmatch}.
Noisy Student trains a student at least as large as its teacher on a far larger unlabeled pool \citep{xie2020noisystudent}, which increases capacity and compute along with the pseudo-labels. For segmentation,
\method{ST++} prefers images whose predictions stay stable across checkpoints
\citep{yang2022stpp}. Semi-supervised detectors train a student and a slowly updated teacher end to end. Unbiased Teacher down-weights overconfident
pseudo-labels \citep{liu2021unbiased}, Soft Teacher weights each pseudo-box by
the teacher's score \citep{xu2021softteacher}, and Efficient Teacher brings
the idea to one-stage You Only Look Once (YOLO) detectors
\citep{xu2023efficientteacher}.

In surgical vision, unlabeled endoscopic video has been used to learn
representations through self-supervised pretraining
\citep{ross2018selfsupervised,ramesh2023dissecting} and to build foundation models pretrained on large collections of endoscopic images and video
\citep{batic2024endovit,jaspers2026surgenetxl}. Generating synthetic surgical
images together with their labels is another way to compensate for scarce
expert annotation \citep{nataraj2025organ}, and for bleeding localization in surgical video, the shape of the target built from each annotated bleeding point changes the accuracy of the trained model \citep{osakabe2025bam}. Semi-supervised instrument
segmenters instead train on the unlabeled frames directly. \method{SegMatch}
adapts FixMatch to instrument segmentation with adversarial strong augmentation \citep{wei2025segmatch}, Min-Max Similarity
adds a contrastive objective over labeled and unlabeled images
\citep{lou2023minmax}, and \method{Surgivisor} is a transformer-based
semi-supervised instrument segmenter \citep{wu2024surgivisor}. Other methods
exploit motion, propagating masks along optical flow \citep{jin2019motionflow}
or synthesizing labeled frames from learned motion
\citep{zhao2020motionflows}. Each of these learners trains on unlabeled frames in
addition to the labeled ones and can therefore be judged against a
compute-matched control (Section~\ref{sec:control}). We keep our own learner minimal (a separate teacher and student with one confidence gate) so that the comparison isolates the contribution of the retained frames.

\subsection{Fair baselines and training budgets}

Semi-supervised gains shrink once the supervised baseline is treated fairly.
When \citet{oliver2018realistic} gave a supervised baseline and several
semi-supervised methods the same model, training procedure and tuning budget,
the gap was smaller than usually reported. Gains shrink again against a
transfer-learning baseline \citep{su2021realistic}, and with foundation
models, parameter-efficient fine-tuning on the labeled data alone often matches semi-supervised
learning \citep{zhang2025revisiting}. In active learning, selection
heuristics give at most marginal gains over a well-regularized random baseline trained identically \citep{munjal2022robust}.
Most reported gains in metric learning vanished once every method was trained and tuned alike \citep{musgrave2020metric}, and many of those in three-dimensional medical segmentation trace back to weak baselines
\citep{isensee2024nnunetrevisited}.

Training compute is a confound of its own, because a baseline trained for
longer can close gaps credited to a method. Detectors trained from scratch for
longer matched ImageNet-pretrained ones on Common Objects in Context (COCO)
\citep{he2019rethinking}, and when pretraining was compared with self-training, every arm was trained to convergence \citep{zoph2020rethinking}. Reporting results
as a function of the compute spent can change which model looks best
\citep{dodge2019showyourwork}, and budgeted training treats the number of
optimization iterations as the resource under study \citep{li2020budgeted}.
In medical image classification, \citet{huang2024systematic} gave every method the same GPU time for tuning
and training. Two-stage self-training builds this confound into its design. We match the supervised control to the teacher's entire run and to every mini-batch of the student, and we show that neither
longer supervised training nor, on EndoVis-2018, a control matched in
optimizer steps closes the gap (Sections~\ref{sec:results_flat}
and~\ref{sec:results_stronger}).

\subsection{Deciding on model updates}

Updating a deployed model calls for an explicit decision rule. A change to one input of a machine-learning (ML) system can alter the whole system \citep{sculley2015debt}. The ML Test Score sets out tests that a model should pass before it reaches production \citep{breck2017mltest}. Procedures for updating
deployed clinical models are still nascent \citep{feng2022aiqi}, and approval
policies without error-rate guarantees let performance erode over successive
modifications, a drift known as bio-creep \citep{feng2021biocreep}. A
non-significant difference does not show that two models perform alike. The two one-sided tests (TOST) procedure asks instead whether the true difference
lies inside a margin \citep{schuirmann1987tost,lakens2017equivalence}.
Because benchmark results move with data sampling, initialization and augmentation, effects need intervals over repeated runs \citep{bouthillier2021variance}. Given typical test-set sizes, many claims
of outperformance in medical imaging could have arisen by chance
\citep{christodoulou2025falsepromises}. \method{PhantomGate} combines these ideas into one decision rule that compares a model with a reference model given the same training, pairs the two over seeds and reads the difference with TOST at a margin stated in units that a surgical team can count.

\section{Data, model and the self-training pipeline}
\label{sec:setup}

\subsection{Benchmarks and endpoints}

We use two public benchmarks throughout (Table~\ref{tab:data}, Fig.~\ref{fig:pool}a), each split by recording unit so that no test frame comes from a sequence or procedure that any run trains on. EndoVis-2018 \citep{allan2020endovis2018}, which records porcine procedures on a da Vinci system, is annotated at 1~Hz, and the organizers removed near-duplicate frames. We
split its training release by video sequence into 1,621 training frames, 149
validation frames from one sequence and 447 test frames from three
held-out sequences.\footnote{We leave out 18 training frames, 10 from sequence 9 and 8
from sequence 11, whose reference masks contain only background and kidney
tissue.} Robust-MIS \citep{ross2021robustmis,maierhein2021heico} records laparoscopic colorectal surgery and annotates a single instrument class. Its training release, which we split by procedure, gives 3,282 training frames, 299 validation frames from two procedures and 1,407 test frames. We keep only the Robust-MIS frames with at least one annotated instrument, and every frame of its unlabeled pool therefore contains one. We convert the masks to polygons at
the native $960\times540$ resolution and drop instances smaller than 20
pixels.

To evaluate on patients who appear nowhere in the study, we also score the official Robust-MIS test release, recorded at the same hospital. Of its three
stages, we leave out Stage~1, which reuses training procedures. Stage~2 holds 447 frames with an instrument from four new procedures of
the training surgery types, and Stage~3 holds 2,230 such frames from ten
sigmoid resections, a type of surgery absent from training. We convert its
masks as for the training release, and none of these frames entered training or
model selection.

On EndoVis-2018 the primary endpoint is the clasper, the jaws that grasp
tissue, and the shaft is secondary. Each EndoVis-2018 model learns all eight part classes of the release (instrument shaft, wrist and clasper, suction instrument, ultrasound probe, clamps, thread and suturing needle), and each result covers only the endpoint it names. The clasper is the more difficult part to segment. With 150 labeled frames a supervised model reaches 0.3836 clasper AP
against 0.6247 for the shaft, which leaves room to measure a change. On
Robust-MIS the endpoint is the single instrument class. We score each
endpoint by mask AP, the multi-threshold metric recommended by Metrics
Reloaded \citep{maierhein2024metrics}, averaged over ten
intersection-over-union (IoU) thresholds as \begin{equation}
  \maskap(c)=\frac{1}{10}\sum_{t\in\{0.50,0.55,\ldots,0.95\}}
  \operatorname{AP}_{t}(c).
  \label{eq:maskap}
\end{equation}
Clasper AP is low in absolute terms because each jaw is a separate instance
that must be matched at strict overlaps. We base every claim in
this paper on paired contrasts rather than on absolute AP.

\begin{table}[!h]
\centering
\caption{Benchmarks, splits and study settings. $B$ counts the
labeled frames, which carry expert masks, and $P$ the retained frames, which
carry the teacher's pseudo-masks (Section~\ref{sec:selftraining}).}
\label{tab:data}
\small
\begin{tabular}{@{}lll@{}}
\toprule
 & EndoVis-2018 & Robust-MIS \\
\midrule
Procedures & porcine, da Vinci & human colorectal, laparoscopic \\
Train / validation / test frames & 1,621 / 149 / 447 & 3,282 / 299 / 1,407 \\
Split unit & video sequence & procedure \\
Primary endpoint & clasper (shaft secondary) & instrument \\
Main settings $(B,P)$ & $(50,150)$, $(150,450)$, $(150,1{,}200)$ & $(150,450)$, $(150,1{,}200)$, $(150,{\approx}2{,}750)$, $(300,900)$ \\
External test & none & official Stage 2 / Stage 3: 447 / 2,230 frames \\
\bottomrule
\end{tabular}
\end{table}

\subsection{Model and training settings}

Every model in the study (teacher, student or control) is the same
COCO-pretrained \citep{lin2014coco} YOLOv12x-seg instance segmenter
\citep{tian2025yolov12,tian2025yolov12segrelease,jocher2023ultralytics},
trained with identical training settings (Table~\ref{tab:impl}). Mosaic
augmentation, which tiles four training images into one, is turned off for
the last 10 epochs of every run, controls included. Within a seed, the
teacher, the student and the compute-matched control
(Section~\ref{sec:control}) differ only in their training frames and their number
of epochs. The learning rate, the number of epochs $E$ and the input size
carry over unchanged from our earlier experiments, where they were set once without a sweep. Every other training setting, including mixup and
copy-paste (both off), is the Ultralytics default. The confidence gate and the
$3B$ pool quota (Section~\ref{sec:selftraining}) were in place before the
first run on either benchmark.
We score each model at its final checkpoint, because a team that trains on
all of its labeled frames deploys the last model. Every experiment is repeated over ten seeds.

\begin{table}[!h]
\centering
\caption{Settings of the self-training experiments. The longer students and the step-matched and mosaic-on controls are defined in Section~\ref{sec:method} and the GPU rerun in Section~\ref{sec:results_stronger}.}
\label{tab:impl}
\small
\begin{tabularx}{\textwidth}{@{}>{\raggedright\arraybackslash}p{2.8cm}X@{}}
\toprule
Item & Setting \\
\midrule
Splits & EndoVis-2018: training sequences 1, 3, 5, 7 and 9 to 15 (1,621 frames), validation sequence 16 (149), test sequences 2, 4 and 6 (447). Robust-MIS: 11 training, 2 validation and 3 test procedures (3,282 / 299 / 1,407 frames). \\
Model & YOLOv12x-seg, COCO-pretrained, Ultralytics 8.3.249; $1024\times1024$ input \\
Optimization & AdamW, initial learning rate $10^{-4}$, weight decay $5\times10^{-4}$, cosine decay to 0.01 of the initial rate; $E=30$ epochs for teacher and student; batch size 3 with gradient accumulation to a nominal batch of 64; three warmup epochs (6.75 for the longer students, matching the warmup mini-batches of the 1,200-frame student); automatic mixed precision \\
Augmentation & hue-saturation-value (HSV) jitter, translation 0.1, scale 0.5, horizontal flip 0.5; mosaic turned off for the last 10 epochs of every run, the last 23 for the longer students and never for the mosaic-on controls; no mixup or copy-paste \\
Teacher inference & half precision, confidence gate $\tau=0.65$, non-maximum suppression at IoU 0.7, at most 300 instances per frame \\
Retained pool & non-empty frames ranked by mean retained confidence; quota $3B$, $8B$ for $P=1{,}200$ and $20B$ for the largest Robust-MIS pool; $P$ counts the frames actually retained \\
Compute matching & compute-matched control trains for $E_{C}$ epochs (Eqs.~\ref{eq:minibatches} and~\ref{eq:epochs}); at $B=150$, 150 epochs for $P=450$ (7,500 mini-batches), 300 for $P=1{,}200$ (15,000) and 598 to 623 for $P\approx 2{,}750$ \\
Evaluation & Ultralytics segmentation validator with confidence threshold 0.001, non-maximum suppression at IoU 0.7, at most 300 detections, 101-point interpolated precision; final checkpoint, no early stopping \\
Seeds & 42 to 51; a seed fixes the labeled sample and the data order; at $B\le50$ a deterministic redraw replaces a sample that misses an endpoint class \\
Software & Python 3.10.0, PyTorch 2.9.1 with CUDA 12.8, Ultralytics 8.3.249; hardware NVIDIA RTX 5000 Ada Generation; the EndoVis-2018 step-matched controls, the GPU rerun and seeds 42 to 45 of the longer 450-frame students on one NVIDIA RTX PRO 6000 Blackwell Max-Q \\
\bottomrule
\end{tabularx}
\end{table}

\subsection{Confidence-gated self-training}
\label{sec:selftraining}

Self-training uses the video in two stages
(Fig.~\ref{fig:teaser}a). Let $\mathcal L_B$ be the $B$ labeled frames of a
run, drawn uniformly with the run seed, and let $\mathcal U$ be the remaining
training frames, used without their masks. We write
$\operatorname{Train}(\theta,\mathcal D,E)$ for $E$ epochs of training on
$\mathcal D$ from parameters $\theta$, and $\theta_0$ for the COCO-pretrained
parameters. The teacher is
\begin{equation}
  \theta_T=\operatorname{Train}(\theta_0,\mathcal L_B,E),\qquad E=30.
  \label{eq:teacher}
\end{equation}
It predicts instances on every frame of $\mathcal U$.\footnote{On Robust-MIS
the teachers of seeds 42 to 46 pseudo-labeled from the checkpoint saved as best
on the two validation procedures. No compute-matched control used validation-based
checkpoint selection, and in both groups of five seeds the student outperforms its compute-matched control at every pool.} For frame
$x_j$, let $p_{jk}$ be the confidence of predicted instance $k$ and
$I_j=\{k:p_{jk}\ge\tau\}$ the instances that pass a confidence gate
$\tau=0.65$. Frames with at least one such instance are ranked by their mean
retained confidence, and the top $P$ form the \emph{retained pool}, with \begin{equation}
  \bar c_j=\frac{1}{|I_j|}\sum_{k\in I_j}p_{jk},\qquad
  \mathcal Q_P=\operatorname{TopP}_{x_j\in\mathcal U,\,|I_j|>0}\ \bar c_j .
  \label{eq:pool}
\end{equation}
Each retained frame keeps all its gated instances as targets. The student
restarts from $\theta_0$ with a newly initialized optimizer, and we write it as \begin{equation}
  \theta_{S}=\operatorname{Train}(\theta_0,\mathcal L_B\cup\mathcal Q_P,E).
  \label{eq:student}
\end{equation}
The fixed gate follows FixMatch \citep{sohn2020fixmatch}. Ranking frames by
confidence and restarting the student from $\theta_0$ follow Curriculum
Labeling \citep{cascantebonilla2021curriculum}.

\begin{figure*}[t]
\centering
\includegraphics[width=\textwidth]{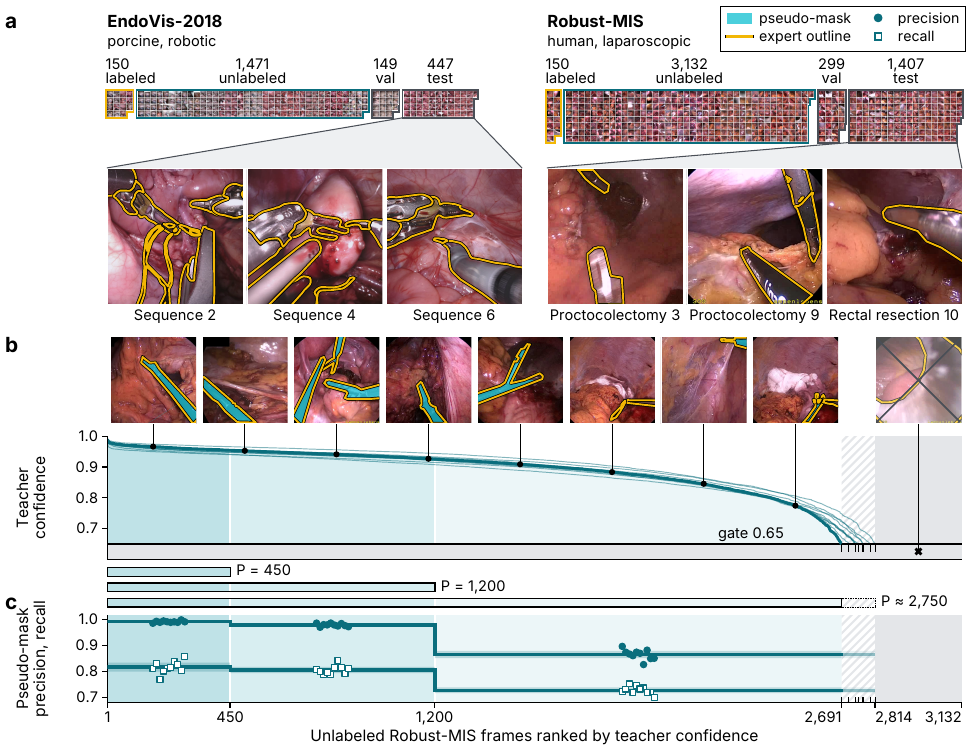}
\caption{Benchmarks and retained pool. (a)~Each split drawn to scale as tiles of dataset frames (one tile per 10 frames), with one internal test frame per test sequence or procedure and its expert outlines. (b)~Teacher confidence for each unlabeled Robust-MIS frame, ranked, for ten seeds. The seed in bold is the one whose frames are shown at eight ranks, a crossed-out frame falls below the gate, and bars mark the nested pools. (c)~Precision and recall (IoU at least 0.5) of the pseudo-masks in the bands of these pools. The last band runs to each seed's own gate. Ticks mark these gates, and hatching shows their range.}
\label{fig:pool}
\end{figure*}

A quota caps the pool at $3B$ frames ($P=450$ at $B=150$), and raising it to
$8B$ ($P=1{,}200$) adds frames of lower teacher confidence from the same
sequences or procedures. On Robust-MIS a quota of $20B$ lets the gate itself set the pool, at about 2,750 frames (Fig.~\ref{fig:pool}b), whereas EndoVis-2018 at $B=150$ leaves only 1,471 unlabeled frames, which makes its 1,200-frame pool close to the largest the split allows.

With one teacher per seed ranking the unlabeled frames for every pool, the Robust-MIS pools are nested, and the change between them is paired through the seed, its labeled sample and a shared teacher.
EndoVis-2018 uses two 450-frame pools, a main pool and a nested pool. The main 450-frame pool and the 1,200-frame pool come from separate teacher runs and have 418 to 436 of the 450 frames in common. A change between them is paired only through the seed and its labeled sample. The nested pool of EndoVis-2018
(Section~\ref{sec:levers_design}) shares the teacher of the 1,200-frame pool and holds the first 450 frames of each seed's 1,200-frame
ranking.

Teacher confidence tracks pseudo-mask quality. We paired pseudo-instances with the withheld expert instances one to one (Hungarian matching, mask IoU at
least 0.5). Instance precision is
0.991 among the 450 most confident Robust-MIS frames and 0.978 from rank 451
to 1,200 (Fig.~\ref{fig:pool}c). Beyond rank 1,200 it falls to 0.864, which
is where the returns of a larger pool flatten
(Section~\ref{sec:results_pays}).

\section{Compute-matched evaluation and the decision rule}
\label{sec:method}

\begin{figure*}[t]
\centering
\includegraphics[width=\textwidth]{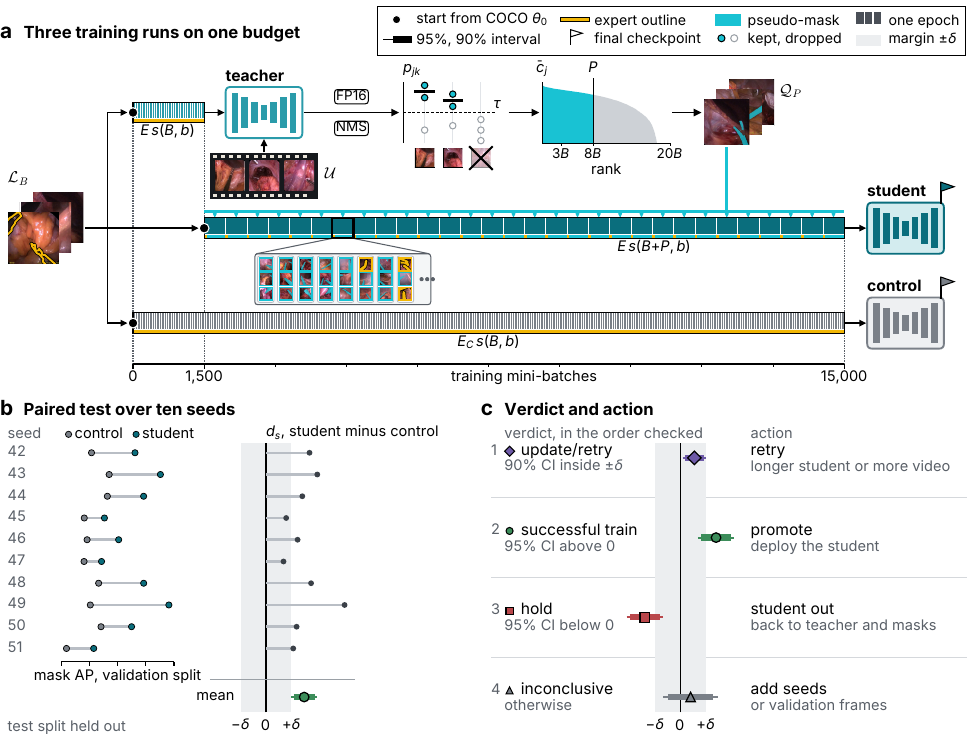}
\caption{\method{PhantomGate}. (a)~Teacher, student and
compute-matched control start from the same COCO weights, each drawn to scale
as one block per epoch on a shared mini-batch axis. The teacher pseudo-labels
the video, gates each instance at $\tau$, ranks frames by mean retained
confidence and keeps the top $P$, and this pool joins each student epoch (the zoom shows one epoch's mini-batches). (b)~Control and student of each seed are
scored on the same validation frames, and the differences collapse into a mean
with its 95\% and 90\% intervals. A team keeps its test split out of the decision.
(c)~The four verdicts in the order they are checked, and their actions. Frames and the ranked curve come from the data, but per-seed values, instance dots and intervals are schematic.}
\label{fig:phantomgate}
\end{figure*}

This section defines the compute-matched control, the checks on the pseudo-masks, the design that separates pool size from student training length and the decision rule (Fig.~\ref{fig:phantomgate}).

\subsection{The compute-matched control}
\label{sec:control}

Self-training is usually judged against the teacher itself, a standard 30-epoch supervised run. That comparison gives the self-training arm more training,
because the arm trains two models and its student passes over $B+P$ frames in
each epoch. The \emph{compute-matched control} removes this advantage. It is a
supervised run on $\mathcal L_B$ alone, from the same COCO checkpoint and with the same training settings, for as many mini-batches as teacher and student
together. With batch size $b$, one epoch over $N$ frames
has $s(N,b)=\lceil N/b\rceil$ mini-batches. Teacher and student together therefore use \begin{equation}
  S_{TS}=E\,s(B,b)+E\,s(B+P,b)
  \label{eq:minibatches}
\end{equation}
mini-batches, and the control trains for
\begin{equation}
  E_{C}=\operatorname{round}\!\left(\frac{S_{TS}}{s(B,b)}\right)
  \label{eq:epochs}
\end{equation}
epochs. At $(B,P)=(150,450)$ with $b=3$, the teacher's 1,500 and the student's
6,000 mini-batches equal the 7,500 of a 150-epoch control. The 1,200-frame pipeline uses 15,000 mini-batches, and its control trains for 300 epochs. The
match leaves out the teacher's single inference pass over the unlabeled
frames, which adds 3\% to 12\% to the training time of teacher and student in
the settings we timed. Leaving it out gives self-training a small advantage, which is far smaller than the additional training that leaves the control within the margin on the primary endpoints (Section~\ref{sec:results_flat}). For seed $s$, the
\emph{value} of self-training is
\begin{equation}
  V_s(P)=\maskap\!\big(\theta_{S,s}(P)\big)-\maskap\!\big(\theta_{C,s}(P)\big),
  \label{eq:value}
\end{equation}
where $\theta_{C,s}(P)$ is the compute-matched control of that seed and pool.
A positive value means that, at a fixed budget, training a student on the retained frames is more effective than training longer on the expert masks. Any change to the pipeline, such as longer student training, is judged against a control matched to its
own budget.

\subsection{Content controls}
\label{sec:content}

\begin{figure*}[t]
\centering
\includegraphics[width=\textwidth]{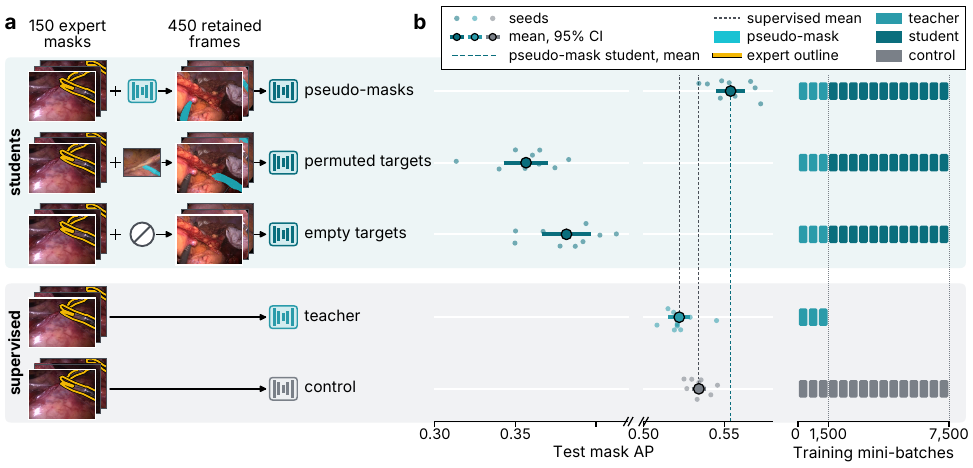}
\caption{Content controls on Robust-MIS at 450 retained frames.
(a)~Each model trains on expert-labeled frames and, for the students, on retained frames carrying their own pseudo-masks, another frame's pseudo-masks
or no masks. (b)~Test mask AP on a broken axis, and training mini-batches, where teacher and student together equal the control.}
\label{fig:content}
\end{figure*}

Two further students, the \emph{content controls}, test whether the
pseudo-masks carry information. Both train on the same $B+P$ frames with the
student's schedule, and only the targets on the retained frames change. The \emph{permuted-target} student receives each retained frame's pseudo-masks from another retained frame by a seeded cyclic shift, which keeps the masks' counts and shapes but no longer matches them to their images. The \emph{empty-target}
student sees every retained frame as instrument-free. If the student outperforms both, its pseudo-masks carry signal (Fig.~\ref{fig:content}), but only its value
$V_s$ shows whether training on that signal yields more than training longer on the expert masks at the same budget.

\subsection{Stronger controls}
\label{sec:stronger}

Because a gain over one control could reflect a weakness of that control, we built four stronger ones, each with the labeled frames and seed of the control it replaces. Two of them train the control for longer, and two
change how it is scored or how its training ends.

The \emph{step-matched} control, on EndoVis-2018, matches optimizer steps
instead of mini-batches. Because Ultralytics accumulates gradients over several mini-batches per optimizer step and ramps that accumulation up during each stage's warmup, two stages take more steps than one stage with as many mini-batches. At $(150,450)$, teacher and student together take 436 optimizer
steps and the compute-matched control 372. At $(150,1{,}200)$ the counts are 873 against 730, and on the largest Robust-MIS pool 1,742 to 1,814 against 1,439 to 1,499.
Doubling the control's training adds far more steps than this gap.

\emph{Best-checkpoint} controls are scored at whichever saved checkpoint has
the highest validation AP and are set against the student at its final or its
best checkpoint. The shared training settings turn mosaic off for the last 10 epochs of each run. Because the schedule counts epochs, that tail is 500
mini-batches for the 300-epoch control but 4,500 for the 1,200-frame student,
which can favor the student. The \emph{mosaic-on} controls remove this asymmetry
by keeping mosaic augmentation on to the last epoch.

The \emph{doubled} control on Robust-MIS is the largest pool's control, trained for about 600 epochs, twice the matched 300. On EndoVis-2018 the 360-epoch step-matched control takes its place. Section~\ref{sec:results_stronger} also reports two
post hoc readings, chosen on test results and therefore unavailable to a
team.

\subsection{Separating pool size from student training length}
\label{sec:levers_design}

At a fixed number of student epochs, a larger pool also trains the student for longer. At 30 epochs the 450-frame student takes 6,000 mini-batches and the
1,200-frame student 13,500. A rise in value between pools can therefore come
from the new frames, the longer training or both. To separate these two levers of self-training, the retained pool and the student's training length, we trained two additional students for each seed on both benchmarks. A
\emph{longer} 450-frame student trains for as many mini-batches as the
1,200-frame student, and a \emph{shorter} 1,200-frame student for as many as
the 450-frame student. Where counts could not match exactly, rounding favors the 450-frame pool, with 13,600 against 13,500 mini-batches at the longer length and 6,000 against 5,850 at the shorter. The two standard
students complete a two-by-two design of retained pool by student length.
With the nested 450-frame pool on EndoVis-2018 (Section~\ref{sec:selftraining}), the pools of this design are nested on both benchmarks.
A fifth Robust-MIS student trains on 1,200 retained frames for twice the
standard length, against the doubled control.

Three further Robust-MIS arms compare the resources with one another
(Section~\ref{sec:results_exchange}). The control of the $(300,900)$ setting
trains on 300 labeled frames, which include each seed's 150, for the same
15,000 mini-batches as the 1,200-frame pipeline. An \emph{expert-mask student} trains on the student's
150 + 1,200 frames for the student's 13,500 mini-batches, with expert masks in place of pseudo-masks, and its budget also counts
the teacher that selected the frames. Last, box-prompted SAM~2
\citep{ravi2024sam2} refines the pseudo-masks of the 1,200 retained frames,
and we set in advance a gain of 0.02 in matched mask IoU with the expert masks
(Section~\ref{sec:selftraining}) as the bar for training a refined student.

\subsection{Paired statistics and the decision rule}
\label{sec:rule}

For the paired differences $d_s$ over $n=10$ seeds we report the mean with its
95\% Student-$t$ confidence interval (CI)
\begin{equation}
  \bar d \;\pm\; t_{0.975,n-1}\,\frac{s_d}{\sqrt n},
  \label{eq:ci}
\end{equation}
where $s_d$ is the standard deviation of the $d_s$. These intervals describe
variation across training seeds on fixed test sets. A non-significant difference cannot tell a true tie from a missed effect. We therefore test equivalence directly with TOST
\citep{schuirmann1987tost,lakens2017equivalence,lakens2018tutorial} at a
margin $\delta=0.02$ AP,
\begin{equation}
  H_{0L}:\mu_d\le-\delta,
  \qquad H_{0U}:\mu_d\ge+\delta,
  \label{eq:tost}
\end{equation}
and call two arms equivalent, a \emph{tie}, when both hypotheses are rejected
at the 0.05 level, that is, when the 90\% interval of the difference lies
inside $\pm\delta$. We write verdicts in small capitals and actions in plain
text. With the 95\% interval $[\mathrm{CI}_L,\mathrm{CI}_U]$
of the value, \method{PhantomGate} returns
\begin{equation}
\text{verdict}=
\begin{cases}
\verdict{update/retry}\ (\text{retry}), & \text{equivalent within } {\pm}0.02\ \text{AP},\\
\verdict{successful train}\ (\text{promote}), & \mathrm{CI}_L>0 \text{ and not equivalent},\\
\verdict{hold}, & \mathrm{CI}_U<0 \text{ and not equivalent},\\
\verdict{inconclusive}\ (\text{add seeds}), & \text{otherwise}.
\end{cases}
\label{eq:verdict}
\end{equation}
The cases are checked in this order (Fig.~\ref{fig:phantomgate}c), which gives a tie precedence. To be promoted, a student has to outperform its control but need not exceed it by the margin. As the two require the same mini-batches and inference time, a team that has trained both incurs no penalty by keeping the better one. The margin marks a difference too small to count, and such a
tie sends the team to a retry. Here
verdicts are read on test splits so that they can be reported, whereas a team applying the rule reads them on a validation split
(Section~\ref{sec:phantomgate}).

Because equivalence trials must state and justify their margin \citep{piaggio2012consort}, we translate ours into correct detections.
We removed correctly detected instances from the predictions of each 1,200-frame control, in random order, until its half-precision mask AP fell by 0.02. This took 75.1 instruments on the Robust-MIS test split ($[73.0,77.1]$
over repetitions, 3.35\% of 2,239) and 50.0 instances on the EndoVis-2018
clasper ($[49.1,50.8]$, 4.15\% of 1,203). We also read the main verdicts over
margins from 0.010 to 0.030.

To test how value changes between two pools we use the per-seed change
$g_s=V_s(1{,}200)-V_s(450)$, which pairs each seed's two values, each already
taken against its own control. The six tests that carry the main claims are the value at
450 and 1,200 retained frames on both benchmarks (for the EndoVis-2018 tie at
450 frames, its TOST) and the two changes between those pools. Holm's
step-down procedure \citep{holm1979simple} over the six keeps the family-wise
error rate at 0.05. All other contrasts are secondary and are reported with
their own intervals. Where all ten seeds agree in sign, an exact sign-flip
test, which does not assume normality, gives $p=0.002$.

Every Robust-MIS setting and the EndoVis-2018 settings at $(50,150)$ and
$(150,450)$ ran in two launches of five seeds, 42 to 46 and then 47 to 51, while EndoVis-2018 at $(150,1{,}200)$ ran as one ten-seed launch. We also read the main
verdicts at $\alpha=0.025$, the 0.05 level split across the two launches.
Section~\ref{sec:results_pays} reports the Holm-corrected tests and both
checks. The contrasts of the mosaic-on controls and of the
two-by-two design were specified before those runs started. The best-checkpoint comparisons and the training curves are sensitivity analyses
of completed runs.

\section{Results}
\label{sec:results}

\subsection{Longer supervised training on 150 masks}
\label{sec:results_flat}

\begin{figure*}[t]
\centering
\includegraphics[width=\textwidth]{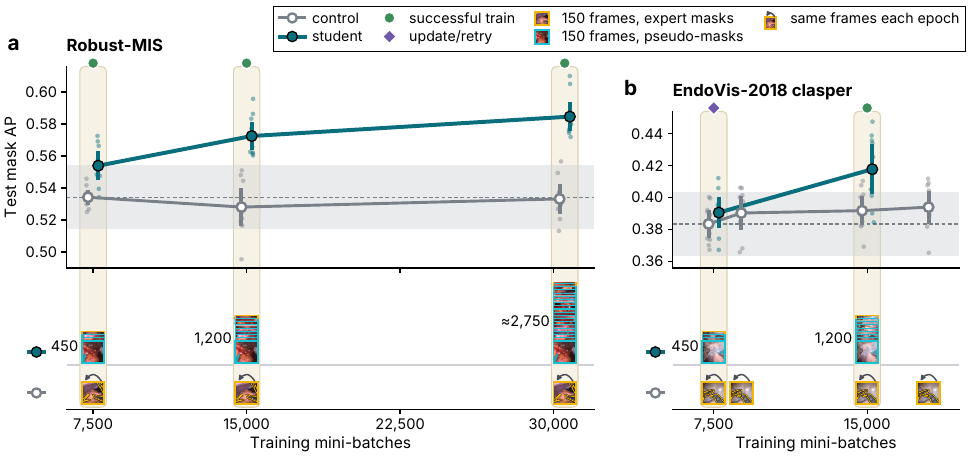}
\caption{Test mask AP against training mini-batches for controls trained longer on 150 expert masks (gray, with the 177- and 360-epoch step-matched controls on EndoVis-2018) and students with 450, 1,200 and about 2,750 retained frames (teal). Means are shown with 95\% CIs, and dots are seeds. The gray
band spans $\pm0.02$ AP around the 150-epoch control, and sand columns pair
runs of equal mini-batches. Above each student is its verdict against the control of the same budget, and below are the frames behind each point.}
\label{fig:flat}
\end{figure*}

The supervised model trained on 150 expert masks has little left to gain from
longer training (Fig.~\ref{fig:flat}, Table~\ref{tab:length}). On Robust-MIS the
control reaches 0.5343 mask AP after 150 epochs and 0.5332 after about 600,
and the paired change of $-0.0010$ from quadrupling its training is
equivalent to no change within $\pm0.02$ (TOST $p=8.7\times10^{-5}$). Even the upper end of the 90\% interval behind that test, $+0.0046$, is less than a tenth of the $+0.0514$ that a student trained on about 2,750 retained frames gains with the same compute (Section~\ref{sec:results_pays}). On the EndoVis-2018 clasper, doubling the training changes AP by $+0.0083$, again equivalent within the margin (upper end
$+0.0173$). Mean clasper AP stays between 0.3836 and 0.3941 over the four
control lengths we trained, from 150 to 360 epochs. The secondary EndoVis-2018 shaft is the exception, as its AP rises by $+0.0143$ when training doubles. The step-matched controls of Section~\ref{sec:results_stronger}, run on a second GPU type, test it directly.

\begin{figure*}[t]
  \centering
  \includegraphics[width=\textwidth]{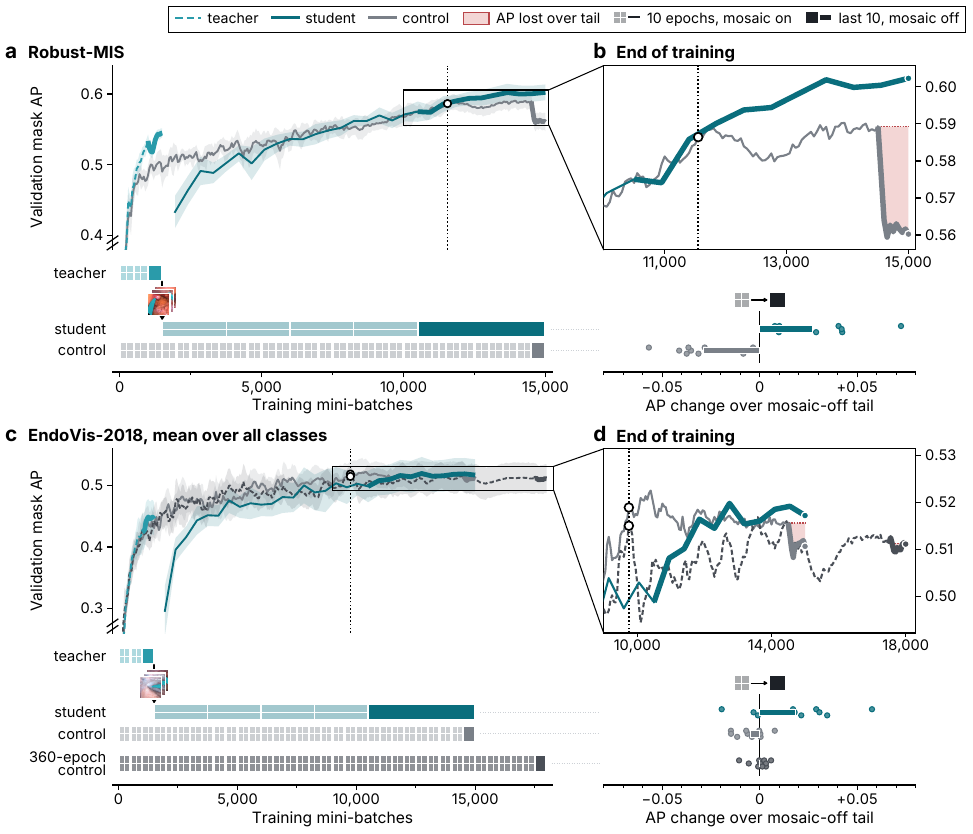}
  \caption{Validation mask AP through training at
$(B,P)=(150,1{,}200)$, mean of ten seeds with 95\% CI (a,~c), and the boxed
end of training (b,~d). EndoVis-2018 is the mean over all classes, with the
360-epoch step-matched control dashed. Lanes show
when each run trains, tiled while mosaic is on and solid for the last 10
epochs without it. Open markers on the dotted line show where the controls come within 0.005 AP of
their maximum before mosaic is turned off. Under each zoom, each dot is one seed's change in AP
over its mosaic-free tail and each bar their mean.}
  \label{fig:control_plateau}
\end{figure*}

The training curves locate the plateau (Fig.~\ref{fig:control_plateau}). On
Robust-MIS the validation AP of the 300-epoch control climbs by $+0.0063$ per 1,000
mini-batches over epochs 150 to 290. At epoch 231 it reaches its plateau, within
0.005 AP of its maximum before mosaic is turned off. On EndoVis-2018, averaged over all classes, the 300-epoch compute-matched control and the 360-epoch step-matched control reach their plateaus at epoch 195. Across separate runs, additional training helps up to 150 epochs, which is why the 30-epoch teacher is an inappropriate reference (Section~\ref{sec:intro}). Beyond that length, on these two endpoints, a
supervised model with 150 masks is limited by its labels rather than by its
training time.

\begin{table}[!h]
\centering
\caption{Accuracy of the compute-matched control by training length, $B=150$,
ten seeds. Each control trained for the epochs matched to the retained pool
shown. Differences are paired by seed. TOST supports equivalence within $\pm0.02$ AP for both Robust-MIS
differences ($p=0.0101$ and $8.7\times10^{-5}$) and the EndoVis-2018 clasper
difference ($p=0.0208$), but not for the EndoVis-2018 shaft difference
($p=0.260$).}
\label{tab:length}
\small
\begin{tabular}{@{}lrlrrrr@{}}
\toprule
Dataset, class & Epochs & Matched pool & Control AP & $\Delta$ vs.\ 150 epochs & 95\% CI & $p$ (difference) \\
\midrule
Robust-MIS & 150 & $P=450$ & $0.5343$ & -- & -- & -- \\
Robust-MIS & 300 & $P=1{,}200$ & $0.5281$ & $-0.0061$ & $[-0.0173,+0.0050]$ & $0.245$ \\
Robust-MIS & 598 to 623 & $P\approx 2{,}750$ & $0.5332$ & $-0.0010$ & $[-0.0080,+0.0060]$ & $0.746$ \\
\midrule
EndoVis-2018, clasper & 150 & $P=450$ & $0.3836$ & -- & -- & -- \\
EndoVis-2018, clasper & 300 & $P=1{,}200$ & $0.3919$ & $+0.0083$ & $[-0.0028,+0.0194]$ & $0.126$ \\
EndoVis-2018, shaft & 150 & $P=450$ & $0.6247$ & -- & -- & -- \\
EndoVis-2018, shaft & 300 & $P=1{,}200$ & $0.6390$ & $+0.0143$ & $[-0.0050,+0.0336]$ & $0.129$ \\
\bottomrule
\end{tabular}
\end{table}

\subsection{Student and control at equal compute}
\label{sec:results_pays}

Spent on a student instead, the same mini-batches improve mask AP on both benchmarks (Table~\ref{tab:ledger}). Self-training with 150
labeled and 1,200 retained frames outperforms its compute-matched control by $+0.0444$ AP on
Robust-MIS and by $+0.0259$ on the EndoVis-2018 clasper, and the secondary
shaft gains $+0.0356$. This Robust-MIS gain does not rest on the 300-epoch control's lower score. Against the 150-epoch control, which scores higher, the student gains $+0.0383$ AP, in all ten seeds. On Robust-MIS, where the gate admits more frames, a
pool of about 2,750 frames raises the value to $+0.0514$, and a pipeline with 300 labeled
and 900 retained frames still gains $+0.0229$. The teacher comparison
misleads on EndoVis-2018 at 450 retained frames. On the clasper, the student outperforms its teacher by $+0.0246$ but is equivalent to its compute-matched control at $+0.0071$, and the gap between the two is the phantom gain of Fig.~\ref{fig:teaser}b. With only 50 expert masks, the student underperforms its control on the clasper in every seed, and Section~\ref{sec:phantomgate} examines why \method{PhantomGate} holds it back.

Value increases with pool size and then saturates. The value, paired seed by
seed, rises from 450 to 1,200 retained frames by $+0.0247$ on Robust-MIS
($[+0.0096,+0.0397]$), where one teacher per seed ranks the frames for every
pool. On EndoVis-2018, where the main 450-frame pool and the 1,200-frame pool come from separate teacher runs, the value rises by $+0.0188$ ($[+0.0034,+0.0342]$). Beyond 1,200 frames the further rise,
$+0.0070$, has an interval covering zero, in line with the fall in pseudo-mask
precision (Fig.~\ref{fig:pool}c). The pseudo-masks themselves carry the
signal. On Robust-MIS at 450 frames, a student trained on them exceeds students given the same images with permuted or empty targets by $+0.1974$
and $+0.1723$ AP (Fig.~\ref{fig:content}).

These verdicts withstand the robustness checks of Section~\ref{sec:rule}. All six main
tests remain significant after Holm's correction (largest adjusted $p$ of
0.0221), and testing at $\alpha=0.025$, to allow for the two five-seed
launches, changes no verdict in Table~\ref{tab:ledger}. Between margins of
0.010 and 0.030 no setting moves between promotion and hold, and
only two verdicts shift, each to or from a tie. Robust-MIS at $(150,450)$ is
promoted for any margin up to 0.0261, and the EndoVis-2018 clasper at
$(150,450)$ remains a tie for any margin of at least 0.0153. No single test unit (one procedure or sequence of the internal test splits) drives the seven comparisons that we scored unit by unit in a separate half-precision rescoring. Dropping any one of these units leaves all seven verdicts unchanged in all 21 subsets, and the mean value is positive in every unit. With three units per split,
this check cannot estimate the variance between them.

\begin{table}[!h]
\centering
\caption{Value of self-training, the student minus its compute-matched control, in mask AP over ten paired seeds, with the two-sided $p$-value and the
\method{PhantomGate} verdict. $\dagger$Secondary endpoint. $\ddagger$Equivalent
within $\pm0.02$ AP (TOST $p=0.00914$).}
\label{tab:ledger}
\small
\setlength{\tabcolsep}{3.5pt}
\begin{tabular}{@{}llrlrrl@{}}
\toprule
Benchmark & $(B,P)$ & Value & 95\% CI & $p$ & Seeds $>0$ & Verdict \\
\midrule
Robust-MIS & $(150,450)$ & $+0.0197$ & $[+0.0118,+0.0276]$ & $0.00032$ & 10/10 & \verdict{successful train} \\
 & $(150,1{,}200)$ & $+0.0444$ & $[+0.0300,+0.0588]$ & $6.35\!\times\!10^{-5}$ & 10/10 & \verdict{successful train} \\
 & $(150,{\approx}2{,}750)$ & $+0.0514$ & $[+0.0424,+0.0605]$ & $4.36\!\times\!10^{-7}$ & 10/10 & \verdict{successful train} \\
 & $(300,900)$ & $+0.0229$ & $[+0.0120,+0.0339]$ & $0.00108$ & 10/10 & \verdict{successful train} \\
\midrule
EndoVis-2018 clasper & $(50,150)$ & $-0.0395$ & $[-0.0534,-0.0256]$ & $0.000121$ & 0/10 & \verdict{hold} \\
 & $(150,450)$ & $+0.0071$ & $[-0.0031,+0.0172]$ & $0.148$ & 8/10 & \verdict{update/retry}$^\ddagger$ \\
 & $(150,1{,}200)$ & $+0.0259$ & $[+0.0123,+0.0395]$ & $0.0020$ & 8/10 & \verdict{successful train} \\
EndoVis-2018 shaft$^\dagger$ & $(150,1{,}200)$ & $+0.0356$ & $[+0.0188,+0.0524]$ & $0.000994$ & 10/10 & \verdict{successful train} \\
\bottomrule
\end{tabular}
\end{table}

\subsection{Student against the stronger controls}
\label{sec:results_stronger}

\begin{figure*}[t]
\centering
\includegraphics[width=\textwidth]{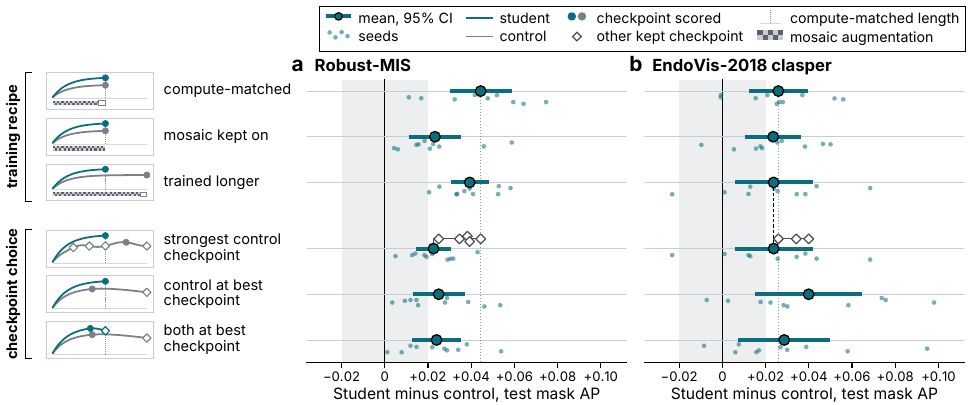}
\caption{Student at 1,200 retained frames minus the compute-matched
control and each stronger one on the internal test splits, on rows shared by (a) and (b). Gray marks the $\pm0.02$ AP margin, cards sketch each control's training and the checkpoint scored, and the dotted teal line carries the compute-matched
mean down the rows. ``Trained longer'' is the doubled control (about 600
epochs) on Robust-MIS and the 360-epoch step-matched control on EndoVis-2018,
where it is also the strongest control checkpoint (dashed line).}
\label{fig:ladder}
\end{figure*}

At 1,200 retained frames the student outperforms every stronger control we built on the internal test splits (Fig.~\ref{fig:ladder}). The student exceeds the doubled Robust-MIS control of about 600 epochs (``trained longer'' in Fig.~\ref{fig:ladder}) by $+0.0393$ AP, and the EndoVis-2018 step-matched control by $+0.0237$ on the clasper and $+0.0308$ on the shaft (Table~\ref{tab:stepmatched}). The student with
450 retained frames is equivalent to this control on the clasper ($+0.0003$, TOST
$p=0.00922$), just as it is equivalent to its compute-matched control. The clasper value still rises between the two pools by $+0.0234$ ($p=0.0276$).

The step-matched controls ran on a second GPU type, and the change of hardware moves the control only marginally. Rerunning each
seed's 150-epoch control on that GPU type changes clasper AP by $+0.0010$ and shaft AP by
$-0.0060$, both equivalent within $\pm0.02$. A same-seed rerun differs from its original by a standard deviation (SD) of about 0.016 AP on the clasper and 0.023 on the shaft, and the paired intervals already include this variation.

Scoring the control at a better checkpoint does not close the gap. Against the Robust-MIS control at its best validation checkpoint the student's advantage is $+0.0250$ AP, and $+0.0240$ when it is also scored at its best checkpoint (Fig.~\ref{fig:ladder}). On the clasper these two
comparisons give $+0.0399$ and $+0.0286$. On EndoVis-2018, whose single 149-frame validation sequence is an imprecise guide, the best-checkpoint row of Fig.~\ref{fig:ladder} even widens the gap, because the control's best-validation checkpoint scores lower on the test split than the final one.

The mosaic-free tail affects the two arms differently
(Section~\ref{sec:stronger}). Over that tail the validation AP of the Robust-MIS control declines by 0.0291, and no seed gains (Fig.~\ref{fig:control_plateau}b).
The student gains $+0.0273$ over its own tail, but those epochs also continue a rising curve, and that gain is not a mosaic effect alone. Part of the
Robust-MIS gap at final checkpoints thus reflects how the two arms end. On EndoVis-2018, averaged over all classes, the control's change over its tail is equivalent to zero ($-0.0050$ AP, TOST $p=5.68\times10^{-5}$). Keeping mosaic augmentation on to the last epoch removes the asymmetry, and the student is promoted, with advantages of $+0.0232$ on Robust-MIS and $+0.0235$ on the clasper (Fig.~\ref{fig:ladder}). The Robust-MIS control itself remains unchanged between 150 and 300 epochs when mosaic stays on throughout ($+0.0004$, equivalent within $\pm0.02$, a descriptive contrast added post hoc).

In two further readings we chose the control's checkpoint using the test results, which favors the control. The first sets the student against each saved checkpoint of the control in turn, with the same choice for every seed, and keeps the choice that leaves the smallest gap. That gap is $+0.0226$ on Robust-MIS and $+0.0237$ on the clasper, where the chosen checkpoint is the final step-matched control itself. The second lets each seed's control take whichever of its saved checkpoints scores best on the test split (on EndoVis-2018, the 150-, 300- and 360-epoch runs). No deployable control can reach this bound, which selects on the test split. We report it as a description and rest no verdict on it. Even so, the student exceeds it by $+0.0191$
on Robust-MIS and by $+0.0179$ on the clasper. Across
the controls we built, which exclude this bound, the student's advantage never
falls below $+0.0226$ on Robust-MIS or $+0.0235$ on the clasper. The
450-frame gains are smaller, and we report them against the compute-matched
control of Table~\ref{tab:ledger}.

\begin{table}[!h]
\centering
\caption{Student minus step-matched control, EndoVis-2018, $B=150$, ten
seeds. Each control trains for the epochs that bring its optimizer steps to
those of teacher and student together, and Steps gives both counts (control /
teacher and student). TOST supports
equivalence within $\pm0.02$ AP for the clasper at $P=450$.}
\label{tab:stepmatched}
\small
\begin{tabular}{@{}llrrrrr@{}}
\toprule
Class & $(B,P)$ & Epochs & Steps & $\Delta$ AP & 95\% CI & $p$ \\
\midrule
clasper & $(150,450)$ & 177 & 437 / 436 & $+0.0003$ & $[-0.0153,+0.0158]$ & $0.969$ \\
clasper & $(150,1{,}200)$ & 360 & 872 / 873 & $+0.0237$ & $[+0.0057,+0.0417]$ & $0.0155$ \\
shaft & $(150,1{,}200)$ & 360 & 872 / 873 & $+0.0308$ & $[+0.0228,+0.0389]$ & $1.17\!\times\!10^{-5}$ \\
\bottomrule
\end{tabular}
\end{table}

\subsection{Retained pool and student training length}
\label{sec:results_levers}

\begin{figure*}[t]
\centering
\includegraphics[width=\textwidth]{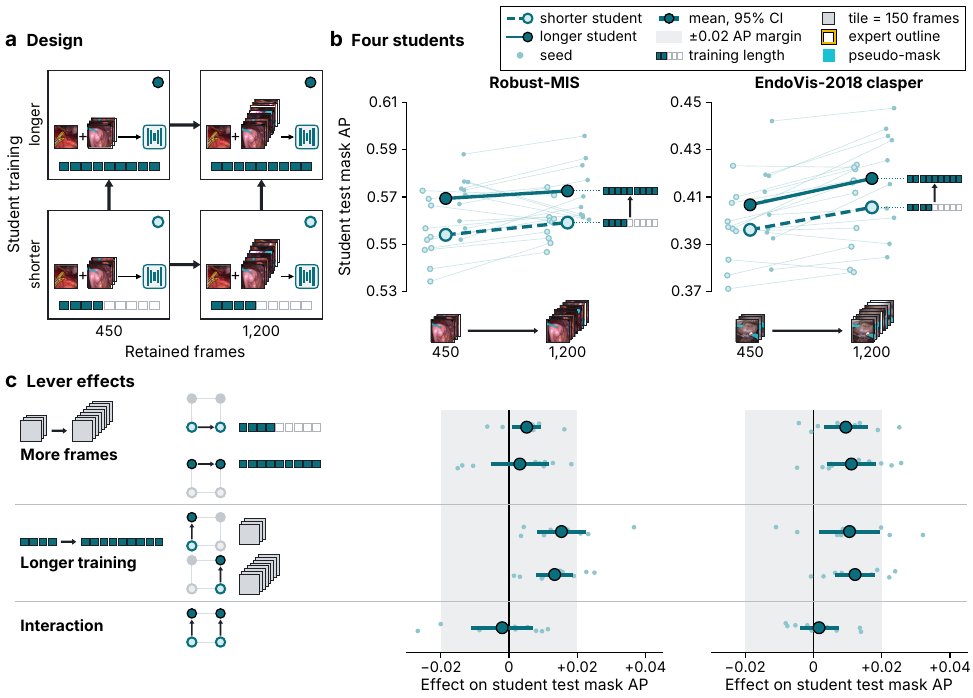}
\caption{Two levers of self-training. (a)~The two-by-two design, in which each student trains on the labeled frames plus 450 or 1,200 retained frames, for a shorter
or longer schedule. (b)~The four students, each seed joined across the two
pools. (c)~Paired lever effects, student minus student, with glyphs marking
the compared students of (a) and gray marking the $\pm0.02$ AP margin. The
EndoVis-2018 450-frame pool here is the nested pool, the first 450 frames of
each seed's 1,200-frame ranking.}
\label{fig:levers}
\end{figure*}

The two-by-two design separates what the additional frames contribute from what the student's longer training contributes (Fig.~\ref{fig:levers}, Table~\ref{tab:levers}). Moving the Robust-MIS student from the shorter to the longer schedule increases AP by $+0.0154$ at 450 frames and by $+0.0134$
at 1,200, whereas at equal student training the larger pool adds little,
$+0.0052$ with the shorter student and $+0.0032$ with the longer one, both
within $\pm0.02$. The student's training therefore carries most of the
Robust-MIS rise from 450 to 1,200 frames. Both levers contribute in about equal measure on the EndoVis-2018 clasper, where the pool adds $+0.0095$ and $+0.0111$ and the longer student $+0.0106$ and $+0.0122$, each interval above zero and inside the margin. On the primary endpoints the two levers add with
no detectable interaction. The interaction's 95\% interval excludes values
larger than 0.0112 on Robust-MIS and 0.0073 on the clasper, and these bounds
are smaller than the length effect on Robust-MIS and than either lever on the
clasper. On the secondary shaft endpoint the levers overlap (interaction $-0.0149$, $[-0.0254,-0.0044]$), and longer student training substitutes for most of the larger pool. Training the student longer is the most efficient retry, as a single Robust-MIS
pool shows. Against a control with mosaic on throughout, the 450-frame student is equivalent ($+0.0050$, within $\pm0.02$). A longer
student on these 450 frames turns the tie into a promotion against the
mosaic-on control of its budget ($+0.0201$) and exceeds its own compute-matched control by
$+0.0412$ AP, close to the $+0.0444$ of 1,200 frames. On EndoVis-2018 the
longer student on the nested 450-frame pool
(Section~\ref{sec:selftraining}) is also promoted ($+0.0148$ on the clasper,
$+0.0337$ on the shaft). This pool, however, does not show a retry turning a
tie into a promotion. Its 30-epoch student already exceeds a 150-epoch control rerun on the same GPU by $+0.0115$ and is equivalent to the step-matched control
($+0.0057$), and lengthening it adds a further $+0.0106$.

The 1,200 frames also add value when the student trains no longer than the
450-frame student. This shorter pipeline outperforms its 150-epoch control by
$+0.0249$ on Robust-MIS and by $+0.0220$ on the clasper. A 1,200-frame
student trained twice as long keeps the value at $+0.0372$ against the
doubled control of about 600 epochs. At 1,200 frames, training the student
longer than the standard length does not raise its AP beyond the margin.
Doubling its training changes its own AP by $-0.0021$, within $\pm0.02$.

\begin{table}[H]
\centering
\caption{Retained pool and student training length, $B=150$, ten seeds, mask
AP. The longer 450-frame student trains for 13,600 mini-batches, against the
13,500 of the 1,200-frame student, and the shorter 1,200-frame student for 5,850,
against the 6,000 of the 450-frame student. Effect rows compare two students and
carry no verdict. In their Reading column, ``within $\pm0.02$'' marks TOST equivalence and ``above zero'' a 95\% CI above zero. Value rows set a pipeline against the compute-matched
control of its own budget.}
\label{tab:levers}
\footnotesize
\setlength{\tabcolsep}{4pt}
\begin{tabular}{@{}llrlrl@{}}
\toprule
Contrast & Benchmark & $\Delta$ AP & 95\% CI & Seeds $>0$ & Reading \\
\midrule
Length, 450 frames & Robust-MIS & $+0.0154$ & $[+0.0083,+0.0224]$ & 10/10 & above zero \\
 & EndoVis-2018 clasper & $+0.0106$ & $[+0.0016,+0.0195]$ & 8/10 & above zero, within $\pm0.02$ \\
Length, 1,200 frames & Robust-MIS & $+0.0134$ & $[+0.0078,+0.0189]$ & 10/10 & above zero, within $\pm0.02$ \\
 & EndoVis-2018 clasper & $+0.0122$ & $[+0.0063,+0.0181]$ & 9/10 & above zero, within $\pm0.02$ \\
Pool, shorter student & Robust-MIS & $+0.0052$ & $[+0.0009,+0.0095]$ & 8/10 & above zero, within $\pm0.02$ \\
 & EndoVis-2018 clasper & $+0.0095$ & $[+0.0030,+0.0159]$ & 8/10 & above zero, within $\pm0.02$ \\
Pool, longer student & Robust-MIS & $+0.0032$ & $[-0.0054,+0.0117]$ & 7/10 & within $\pm0.02$ \\
 & EndoVis-2018 clasper & $+0.0111$ & $[+0.0040,+0.0183]$ & 9/10 & above zero, within $\pm0.02$ \\
Interaction & Robust-MIS & $-0.0020$ & $[-0.0112,+0.0072]$ & 6/10 & within $\pm0.02$ \\
 & EndoVis-2018 clasper & $+0.0016$ & $[-0.0041,+0.0073]$ & 5/10 & within $\pm0.02$ \\
\midrule
Value, longer student, 450 frames & Robust-MIS & $+0.0412$ & $[+0.0299,+0.0526]$ & 10/10 & \verdict{successful train} \\
 & EndoVis-2018 clasper & $+0.0148$ & $[+0.0042,+0.0254]$ & 8/10 & \verdict{successful train} \\
Value, shorter student, 1,200 frames & Robust-MIS & $+0.0249$ & $[+0.0192,+0.0306]$ & 10/10 & \verdict{successful train} \\
 & EndoVis-2018 clasper & $+0.0220$ & $[+0.0084,+0.0356]$ & 9/10 & \verdict{successful train} \\
Value, 1,200 frames, double length & Robust-MIS & $+0.0372$ & $[+0.0272,+0.0472]$ & 10/10 & \verdict{successful train} \\
\bottomrule
\end{tabular}
\end{table}

\subsection{Trade-offs between resources}
\label{sec:results_exchange}

These comparisons express each resource in terms of the others (Table~\ref{tab:exchange}). On Robust-MIS, 1,200 retained frames contribute about as much as 150 further expert masks at equal compute. The student
reaches 0.5725 AP, and a control trained on 300 expert masks for 15,000
mini-batches reaches 0.5643. Because each seed's 300 labeled frames contain
its 150, the comparison pairs by seed, and the difference of
$+0.0083$ is equivalent within $\pm0.02$ (TOST $p=0.0181$).
Section~\ref{sec:results_external} repeats this comparison on the official
test release.

An expert mask nevertheless contributes more than a pseudo-mask on the same frame. The expert-mask student (Section~\ref{sec:levers_design}), which trains for 13,500 mini-batches on the student's 150 + 1,200 frames with expert masks in place of pseudo-masks, reaches 0.6189 AP, $+0.0907$ above the compute-matched control and $+0.0463$ above the self-trained student, in every seed. The pseudo-masks thus deliver about half of what expert masks on these 1,200
frames would add, without additional annotation, and the other half remains available to a better labeler. In a first
attempt at a better labeler, we refined the teacher's 1,200-frame pseudo-masks with box-prompted
SAM~2 \citep{ravi2024sam2}. Their matched IoU with the expert masks rose by
$+0.0180$, positive in every seed, but the mean stayed below
the 0.02 IoU that we had set in advance as the bar for training a refined student, and we therefore did not train one.

\begin{table}[H]
\centering
\caption{What each resource adds with 150 expert masks, mask AP over ten paired
seeds. Upper-block changes are set against the model they modify and carry no
verdict (``within $\pm0.02$'' marks TOST equivalence). The lower block gives each
pipeline's value against its compute-matched control.}
\label{tab:exchange}
\small
\setlength{\tabcolsep}{3.5pt}
\begin{tabular}{@{}lllr@{}}
\toprule
Change & Benchmark & Effect [95\% CI] & Reading \\
\midrule
Supervised training $\times4$ & Robust-MIS & $-0.0010$ $[-0.0080,+0.0060]$ & within $\pm0.02$ \\
Supervised training $\times2$ & EndoVis-2018 clasper & $+0.0083$ $[-0.0028,+0.0194]$ & within $\pm0.02$ \\
Longer student, same 450 frames & Robust-MIS & $+0.0154$ $[+0.0083,+0.0224]$ & above zero \\
750 more retained frames, equal student length & Robust-MIS & $+0.0032$ $[-0.0054,+0.0117]$ & within $\pm0.02$ \\
1,200 retained frames instead of 150 more masks & Robust-MIS & $+0.0083$ $[-0.0025,+0.0191]$ & within $\pm0.02$ \\
Expert masks instead of pseudo-masks, same frames & Robust-MIS & $+0.0463$ $[+0.0345,+0.0581]$ & above zero \\
\midrule
Student, 1,200 retained frames & Robust-MIS & $+0.0444$ $[+0.0300,+0.0588]$ & \verdict{successful train} \\
 & EndoVis-2018 clasper & $+0.0259$ $[+0.0123,+0.0395]$ & \verdict{successful train} \\
Longer student, 450 retained frames & Robust-MIS & $+0.0412$ $[+0.0299,+0.0526]$ & \verdict{successful train} \\
Student trained twice as long, 1,200 frames & Robust-MIS & $+0.0372$ $[+0.0272,+0.0472]$ & \verdict{successful train} \\
\bottomrule
\end{tabular}

\vspace{2pt}
\footnotesize 0.02 AP is about 75 correctly detected instruments of 2,239 on
the Robust-MIS test split and about 50 on the EndoVis-2018 clasper.
\end{table}

\begin{figure*}[t]
\centering
\includegraphics[width=\textwidth]{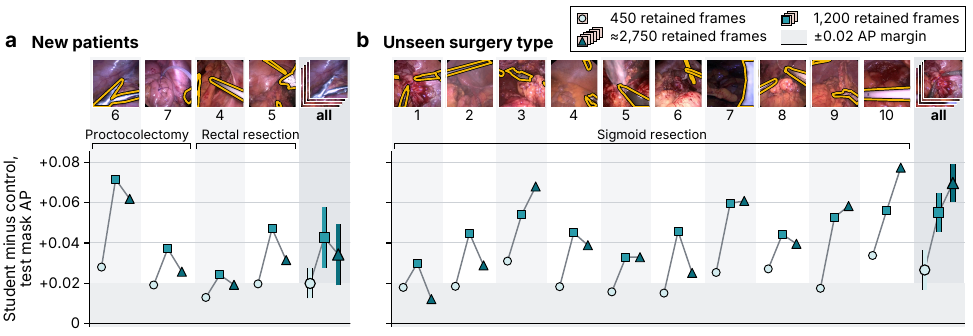}
\caption{(a)~New patients and (b)~an unseen surgery type in the official
Robust-MIS test release, rescored in half precision. Each column is one procedure, shown by a frame with expert outlines above the student minus the compute-matched control at three pool sizes. The last column pools all frames, with 95\% CIs over ten seeds.}
\label{fig:external}
\end{figure*}

\subsection{New patients and an unseen surgery type}
\label{sec:results_external}

The Robust-MIS gains persist on the official test release
(Fig.~\ref{fig:external}, Table~\ref{tab:external}). We obtained them from a separate half-precision rescoring of the same final checkpoints and never set them against the values above. On the four new-patient procedures of
Stage~2, the 1,200-frame student outperforms the compute-matched control of the main study by $+0.0427$ AP, and on the ten sigmoid resections of Stage~3, a
surgery type absent from training, by $+0.0550$. Each pool size receives the
same verdict as on the internal split. The value is positive in every one
of the 14 external procedures at each pool size, and each interval stays above zero in a
bootstrap that resamples seed pairs and, within each stage, procedures. At
1,200 retained frames this bootstrap gives $[+0.0401,+0.0628]$ on Stage~3.

The release also holds frames without an instrument, 67 in Stage~2 and 650
in Stage~3, which the AP above never scores. At a fixed confidence
of 0.25 the 1,200-frame student produces more false alarms on them than its control on Stage~2 (0.215 against 0.143 per frame) and about as many on
Stage~3 (0.268 against 0.277). In a post hoc analysis over all
frames of a stage, with these included, it still exceeds the control by $+0.0413$ AP on Stage~2 and $+0.0492$ on Stage~3, and each pool size keeps its verdict.
When we threshold the student to the recall of its control, it produces no more false alarms on Stage~3 at any pool size, and 0.06 to 0.10 more per frame on
the 67 frames of Stage~2.

We also rescored the resource trade-offs and the teacher comparisons on the external stages. The 1,200-frame student is
equivalent to the control trained on 300 expert masks on Stage~2
($+0.0009$, TOST $p=0.0067$) and exceeds it on Stage~3 ($+0.0190$,
$[+0.0059,+0.0322]$). It exceeds its own teacher by $+0.0636$ AP on
Stage~2 and $+0.0548$ on Stage~3. With 300 labeled frames the student
is promoted on both stages, by $+0.0178$ on Stage~2 and $+0.0320$ on
Stage~3.

\begin{table}[H]
\centering
\caption{Robust-MIS self-training minus its compute-matched control at $B=150$
on the internal test split and the official test release, mask AP with 95\% CI,
ten seeds, half-precision rescoring. The internal column comes from the same
rescoring and can therefore differ from Table~\ref{tab:ledger} in the fourth
decimal. The student outperforms its control in all ten seeds in every entry, and every entry receives the verdict \verdict{successful train}.}
\label{tab:external}
\small
\begin{tabular}{@{}llll@{}}
\toprule
$(B,P)$ & Internal (1,407 frames) & Stage 2 (447) & Stage 3 (2,230) \\
\midrule
$(150,450)$ & $+0.0199$ $[+0.0119,+0.0278]$ & $+0.0199$ $[+0.0125,+0.0273]$ & $+0.0266$ $[+0.0169,+0.0363]$ \\
$(150,1{,}200)$ & $+0.0444$ $[+0.0298,+0.0589]$ & $+0.0427$ $[+0.0278,+0.0576]$ & $+0.0550$ $[+0.0455,+0.0645]$ \\
$(150,{\approx}2{,}750)$ & $+0.0518$ $[+0.0428,+0.0608]$ & $+0.0343$ $[+0.0190,+0.0495]$ & $+0.0697$ $[+0.0602,+0.0791]$ \\
\bottomrule
\end{tabular}
\end{table}

\subsection{Sources of the additional AP}
\label{sec:results_qualitative}

The additional AP comes from finding more instruments when every detection is
counted. We measured this in a separate half-precision rescoring of the ten seed pairs, reported on its own. At IoU 0.5, the 1,200-frame student's maximum recall is 3.2 percentage points higher than its control's on Robust-MIS and 3.4 on the EndoVis-2018 clasper, in every seed on both benchmarks. The reduction in AP caused by false alarms is unchanged ($-0.0001$, $[-0.0067,+0.0066]$ on Robust-MIS).

\begin{figure*}[t]
\centering
\includegraphics[width=\textwidth]{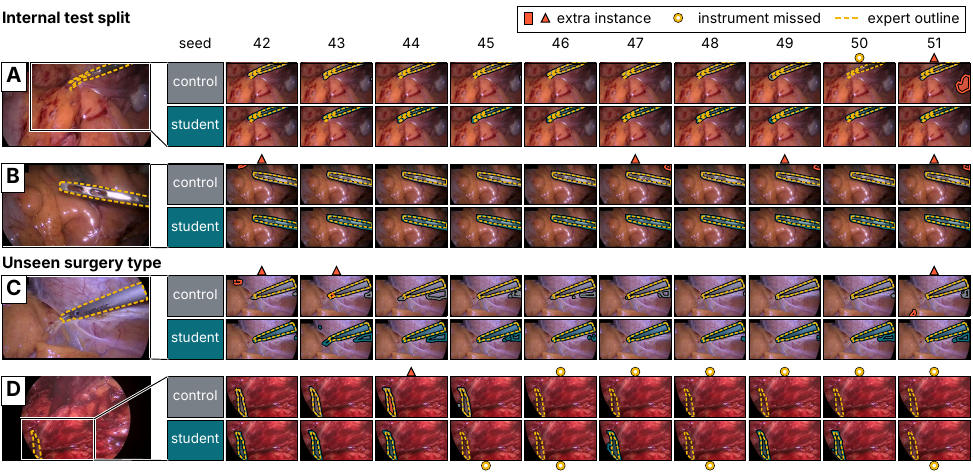}
\caption{Predictions of the ten seeds of the compute-matched
control and of the student with 1,200 retained frames on two internal test
frames (A,~B) and two of the unseen surgery type (C,~D), at confidence 0.25, rescored in half precision. The left column shows each full frame with the enlarged region boxed. Markers flag seeds with an extra, spurious instance or a missed instrument.}
\label{fig:qualitative}
\end{figure*}

Fig.~\ref{fig:qualitative} shows four frames seed by seed, at confidence 0.25.
We chose its frames by a stated rule, taking the frames at the 90th and 95th percentile of the per-image difference in multi-instance Dice (MI-DSC; \citealp{ross2021robustmis}) between student and control, averaged over ten seeds, on the internal test split and on the unseen surgery type (frames A to D). The control adds spurious detections at the edge of the
view in four of ten seeds on frame~B and misses the edge instrument on frame~D in six, whereas the student adds no spurious detection on these frames and
misses that instrument in four. These frames illustrate where the student helps most and are not representative. On frames that contain an instrument, at a single
threshold such as 0.25 the student trades some recall for fewer false alarms, which is why every verdict uses AP
over all confidences.

\section{The decision rule in practice}
\label{sec:phantomgate}

To run \method{PhantomGate}, a team supplies its labeled frames, a validation split annotated in addition to the training masks, and its unlabeled video. The rule repeats the measurement of Section~\ref{sec:method} on these inputs.
It trains teacher, student and compute-matched control over paired seeds and
returns one of the four verdicts of Eq.~\ref{eq:verdict}, each linked to an action
(Fig.~\ref{fig:phantomgate}). After \verdict{successful train}, the team deploys
the student of one seed that it chose before training. In every promoted setting of
Table~\ref{tab:ledger}, each seed's student outperforms its control or falls below it by less than 0.001 AP. \verdict{update/retry} means that, at this budget, the retained frames do not yet justify the training they require. The team then retries by training the student longer or adding retained frames and judges the result against a control
matched to the new budget. As each retry is a further look at the data, a team that may decide more than once fixes the number of looks $K$ in advance and tests each at level $\alpha/K$ (Table~\ref{tab:oc}). \verdict{hold} sends the
team back to its teacher and its masks, and \verdict{inconclusive} asks for
more seeds or more validation frames. A ten-seed decision takes 30 training runs (30.4 GPU-hours for the 450-frame EndoVis-2018 pipeline, 45.9 GPU-hours for the 1,200-frame pipeline), and applying the rule itself needs no GPU.

\begin{figure}[t]
  \centering
  \includegraphics[width=\textwidth]{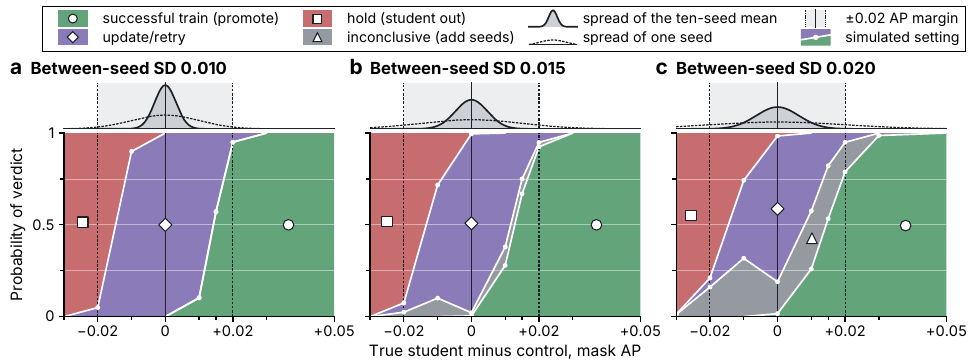}
  \caption{Probability of each \method{PhantomGate} verdict against the true
student-minus-control difference, for ten seeds and one look, at three
between-seed SDs. Dashed lines mark the $\pm0.02$ AP margin. Above each panel is the spread of one seed's difference and of the ten-seed mean at a true
difference of zero.}
  \label{fig:oc}
\end{figure}

We characterize the rule's error rates by simulation. Each simulated comparison draws $n$ normal per-seed differences around a true contrast with a fixed between-seed SD of 0.010, 0.015 or 0.020 AP, close to the range of between-seed SDs in this study, 0.0111 to 0.0201 AP. We apply the
rule with the paired interval and TOST at
level $\alpha/K$ for a plan of $K$ looks ($\alpha=0.05$, 100,000 replicates
per setting). With ten seeds and one look, the rule promotes a student without
a true gain in at most 1.6\% of comparisons, recognizes a true tie in at least
79.4\% and promotes a true gain of $+0.03$ AP in at least 98.6\%
(Fig.~\ref{fig:oc}, Table~\ref{tab:oc}). Ties are more difficult to establish when seeds vary more, and testing each of $K$ looks at $\alpha/K$ lowers the rates of promotion and ties alike. A plan with several looks therefore needs more seeds.
With 20 seeds the rule promotes a gain inside the margin less often than with 10, because the additional seeds more often confirm it as a tie and a tie takes precedence.
While a few pilot seeds estimate a team's own spread only approximately, the spreads measured here are a starting point for similar data. We also applied the rule to a
known tie, the clasper difference between same-seed runs of the 150-epoch
EndoVis-2018 control on two GPU types (Section~\ref{sec:results_stronger}),
and it returned a tie (TOST $p=0.00228$).

\begin{table}[!h]
\centering
\caption{Operating characteristics of the decision rule for ten seeds and one
look unless marked ($K$ planned looks, each at level $0.05/K$), in percent of
simulated comparisons. SD is the between-seed SD of the value contrast.}
\label{tab:oc}
\small
\begin{tabular}{@{}rrrr@{}}
\toprule
 & \multicolumn{2}{c}{True $\Delta=0$} & True $\Delta=+0.03$ \\
\cmidrule(lr){2-3}\cmidrule(l){4-4}
SD & \textsc{successful train} & \textsc{update/retry} & \textsc{successful train} \\
\midrule
0.015 & 0.4 & 97.4 & 100.0 \\
0.020 & 1.6 & 79.4 & 98.6 \\
0.020, $K=3$ & 0.7 & 49.6 & 93.9 \\
0.020, $K=5$ & 0.4 & 35.7 & 89.6 \\
\bottomrule
\end{tabular}
\end{table}

Near the margin, fewer seeds often change the verdict. Five-seed subsets return the ten-seed
verdict in only 49.2\% of cases at EndoVis-2018 $(150,450)$ (34 of the 252
would promote the student), in 65.1\% at EndoVis-2018 $(150,1{,}200)$, in
94.4\% at Robust-MIS $(150,450)$ and in every case at EndoVis-2018 $(50,150)$
and at Robust-MIS with $P=1{,}200$ and $P\approx 2{,}750$. No seven-seed
subset returns \verdict{hold} where ten seeds promote, or the reverse, and at
EndoVis-2018 $(150,450)$ seven seeds already return the ten-seed verdict in
89.2\% of subsets.

The rule rejects an update that both content controls would accept. The EndoVis-2018 student trained with 50 expert masks outperforms the permuted-target and empty-target students by $+0.1013$ and $+0.0394$ AP and would pass either content control, and a check against its teacher misses the shortfall as well. Against its compute-matched control, the student underperforms on the clasper in all ten seeds
($-0.0395$, Table~\ref{tab:ledger}), and \method{PhantomGate} holds it back.

A team decides on its own validation split and keeps its final test set
untouched. Run on the 299 frames of the two Robust-MIS validation procedures, the rule returns the test-split verdict in all four main Robust-MIS settings and for the longer, shorter and double-length students against their own compute-matched controls. Because all of these settings are promoted on the test split, none of them tests agreement near the margin. For seeds 42 to 46 these validation procedures were also used to choose the Robust-MIS teacher checkpoint and are therefore not fully independent of training. Yet seeds 47 to 51, whose teachers used their final checkpoint, show a larger mean validation value than seeds 42 to 46 in all four main settings. On EndoVis-2018, the validation split is a single 149-frame sequence, on which the 1,200-frame clasper value is $+0.0140$ ($[-0.0146,+0.0426]$) and the rule returns \verdict{inconclusive}, asking for more validation frames before the test split is ever touched. A decision split should span several procedures or sequences.

\section{Discussion}
\label{sec:discussion}

\subsection{Effect of additional training on student and control}

Additional training improves AP when it is spent on a more diverse set of images. Up to about 150 epochs, longer training on the 150 labeled frames helps, and this climb from the 30-epoch teacher is the phantom gain of Fig.~\ref{fig:teaser}b. It makes up 71\% of the student's $+0.0246$ gain over its teacher on the EndoVis-2018 clasper at 450 retained frames, and the remaining value of $+0.0071$ lies inside the margin. The compute-matched control
spends its epochs beyond 150 revisiting the same labeled frames, and its
accuracy stays within the margin. With 1,200 retained frames, the student instead spends the
same mini-batches on nine times as many images, and each frame that the control
never sees carries a mask drawn by the teacher. On Robust-MIS at 450 retained frames, students given the same images with permuted or empty targets fall far below the student (Fig.~\ref{fig:content}), which places the signal in the pairing of each image with its mask. This view also explains the effects of the two levers. A student trained longer learns more from a training set that is already far more diverse than the control's, and a larger pool widens that set further until, on
Robust-MIS, the teacher's confidence and the precision of its pseudo-masks
fall off beyond about 1,200 frames. These results agree with Noisy Student
training \citep{xie2020noisystudent}, which benefits from a large unlabeled
set. In that work, a larger share of unlabeled images per batch lets the student
train longer on them and reach higher accuracy.

\subsection{Recommendations for surgical teams}

For a team adapting an instrument segmenter, the results translate into five
recommendations.
\begin{enumerate}
\item Name the endpoint and the metric before training anything, and run the
rule on that metric, as this paper does with mask AP over all confidences.
\item Secure enough expert masks to train a reliable teacher. With 50 masks on
EndoVis-2018, the student underperforms its control on the clasper in every seed
(Section~\ref{sec:phantomgate}).
\item Spend surplus GPU time on a student rather than on longer supervised training,
which stays within the margin on the primary endpoints of both benchmarks.
\item When the verdict is a tie, retry by training the student longer before collecting more video. On Robust-MIS, a 450-frame pipeline whose student trains longer reaches a value of $+0.0412$, close to what 1,200 frames give.
\item Judge every new pipeline against a control matched to its own budget,
and decide on a validation split that spans several procedures.
\end{enumerate}

\subsection{Stronger learners}

The same paired test applies to stronger learners. Consistency methods
\citep{tarvainen2017meanteacher,sohn2020fixmatch} and \method{SegMatch}
\citep{wei2025segmatch} spend unlabeled frames inside a single training run,
and a compute-matched control would show how much of their gain longer
supervised training also reaches. Promptable segmentation models such as SAM
\citep{kirillov2023sam} could refine the teacher's pseudo-masks, and
pseudo-labels from foundation models already help surgical tool segmentation
\citep{sachdeva2024phase}. Box-prompted SAM~2 raised the agreement of our
pseudo-masks with the expert masks in every seed, although its mean gain
stayed below the bar we had set in advance for training a refined student.
Yet expert masks on these retained frames approximately double the student's value (Section~\ref{sec:results_exchange}). The paired test would also show whether a stronger learner draws value from a smaller pool.

\subsection{Limitations}

All experiments use one two-stage training setup and one detector family,
YOLOv12x-seg. The unlabeled pools are annotated keyframes of the training
procedures with their masks withheld. On Robust-MIS we kept only frames that contain an instrument. This filter relies on the expert annotation but changes the pool only marginally. Of the 642 training frames that it drops, the gate passes a median of 7.9\% over seeds. A median of 4 of them would rank among the 1,200 retained frames, and the frames that pass would form 1.84\% of the largest pool. Raw video also brings blur
and near-duplicate frames, and on the instrument-free frames of the official
release the student produces more false alarms on Stage~2, though not enough to
change a verdict (Section~\ref{sec:results_external}).

Because pools were measured at two sizes on EndoVis-2018 and three on Robust-MIS, the point where returns flatten is located only coarsely. The shared training settings count the mosaic-free tail in epochs, which favors the student on Robust-MIS.
The mosaic-on controls remove that asymmetry, and the student still outperforms them at 1,200 retained frames on the internal test splits. The official test release, which replicates the Robust-MIS gains,
comes from the same hospital, and EndoVis-2018 rests on one test split of three sequences. The
verdicts here were computed on completed studies, and prospective use needs a
validation split kept apart from the final test set
(Section~\ref{sec:phantomgate}). The next direct tests of this paired comparison are a second learner, raw video and the official EndoVis-2018 test set.

\section{Conclusion}
\label{sec:conclusion}

This paper shows that, under a compute-matched comparison with 150 expert masks, unlabeled surgical video improves instrument segmentation in mask AP, and that the student delivers this gain. Longer supervised training stays within the margin, whereas a student given the same mini-batches and 1,200 retained frames improves mask AP by $+0.0444$ on Robust-MIS and $+0.0259$ on the EndoVis-2018 clasper, and by at least $+0.0226$ and $+0.0235$ against every stronger control we built on the internal test splits. The student's training length and the retained pool
combine without detectable interaction on the primary endpoints, and training the student longer is a retry that needs no new video. The Robust-MIS gains persist on new patients and an unseen surgery type. A team with
masks and video should give its surplus compute to a student and judge the student against a control given equal training. \method{PhantomGate} then tells the team whether to deploy the student.

\section*{Data and code availability}

EndoVis-2018 \citep{allan2020endovis2018} and Robust-MIS
\citep{ross2021robustmis,maierhein2021heico} are public surgical-video
datasets, collected under the providers' ethics approvals and used under their
access terms. \method{PhantomGate}, the training and analysis code and a
results archive will be made public at \url{https://github.com/felirox/PhantomGate} on
acceptance, under the PolyForm Noncommercial License 1.0.0. Until then, they are available to the editors and reviewers on request. The archive holds the
per-seed results behind every reported comparison, the split manifests, the
labeled sample of every seed, the run configurations and the scripts for the
mini-batch accounting, the content-control targets, the paired intervals and
the equivalence tests, with the software environment and the pretrained
checkpoint pinned. Trained checkpoints are available from the corresponding
author on request.

\section*{Declaration of competing interest}
Kenji Kawashima holds stock in RiverField Inc., a surgical robotics company.
Niran Nataraj declares no competing interests.

\section*{Funding}
This work was supported by JSPS KAKENHI Grant Number 25H00717.

\section*{CRediT authorship contribution statement}
\textbf{Niran Nataraj}: Conceptualization, Methodology, Software,
Validation, Formal analysis, Investigation, Data curation, Visualization, Writing - original draft, Writing - review \& editing. \textbf{Kenji
Kawashima}: Resources, Supervision, Project administration, Funding
acquisition, Writing - original draft, Writing - review \& editing.

\section*{Declaration of generative AI and AI-assisted technologies in the manuscript preparation process}
During the preparation of this work, the authors used Grammarly to improve the
clarity, readability and academic presentation of the English text. After
using this service, the authors reviewed and edited the manuscript as needed
and take full responsibility for the content of the published article.

\bibliography{references}

\end{document}